\documentclass[conference]{IEEEtran}
\usepackage{times}

\usepackage[numbers]{natbib}
\usepackage{multicol}
\usepackage[bookmarks=true]{hyperref}

\usepackage{amsmath,amssymb}
\usepackage{graphicx}
\usepackage{booktabs}
\usepackage{multirow}
\usepackage{tabularx}
\usepackage{xspace}
\usepackage[table]{xcolor}
\usepackage{algorithm}
\usepackage[noend]{algorithmic}
\hypersetup{
  pdftitle={Loss Goes Down, the Robot Picks the Wrong Bowl: Embodied Priors Make Coding Agents Lifelong Robot Learners},
  pdfauthor={Zirui Li, Zhiqi Mao, Kuiyu Chen, Zhi Hou, Yangang Ren, Dongming Wu, Qihang Huang, Ziwei Liu, Chen Lv},
  pdfsubject={Robotics},
  pdfkeywords={continual learning; vision-language-action models; coding agents}}

\newcommand{\method}{PACE\xspace}
\newcommand{\Tone}{$\mathcal{T}_1$\xspace}
\newcommand{\Ttwo}{$\mathcal{T}_2$\xspace}
\newcommand{\Tthree}{$\mathcal{T}_3$\xspace}
\newcommand{\Tnew}{$\mathcal{T}_4$\xspace}
\newcommand{\Ret}{\mathrm{Ret}}
\newcommand{\Acq}{\mathrm{Acq}}
\newcommand{\E}{\mathcal{E}}
\newcommand{\I}{\mathcal{I}}

\definecolor{cTeal}{HTML}{2AB7B7}  \definecolor{cTealL}{HTML}{DDF4F4} \definecolor{cTealD}{HTML}{138A8A}
\definecolor{cCoral}{HTML}{F07C6C} \definecolor{cCoralL}{HTML}{FCE3DF}
\definecolor{cSlate}{HTML}{3E4A59} \definecolor{cGray}{HTML}{EEF1F4}
\newcommand{\grouprow}[2]{\rowcolor{cGray}\multicolumn{#1}{l}{\textit{#2}}\\}
\newcolumntype{N}{>{\centering\arraybackslash}p{4.6mm}}
\newlength{\dbunit}
\newcommand{\databar}[2]{\textcolor{#2}{\rule{#1\dbunit}{1.6mm}}}
\newcommand{\teasercaption}{\textbf{Loss goes down, the robot picks the wrong bowl.} Top: with only training telemetry, a coding agent's weight patches lower the loss, yet the robot picks the wrong bowl (new task: 0/50). Bottom: with embodied priors, \method finds where behavior breaks; an update built from this diagnosis reaches 46/50 and keeps 53 of 68 old episodes that naive fine-tuning forgets.}

\begin{document}

\title{Loss Goes Down, the Robot Picks the Wrong Bowl:\\
Embodied Priors Make Coding Agents Lifelong Robot Learners}

\author{\authorblockN{Zirui Li$^{1,*}$, Zhiqi Mao$^{1,*}$, Kuiyu Chen$^{1}$, Zhi Hou$^{2}$, Yangang Ren$^{1}$, Dongming Wu$^{3}$, Qihang Huang$^{1}$,\\ Ziwei Liu$^{1}$, and Chen Lv$^{1,\dagger}$}
\authorblockA{$^{1}$NTU\quad $^{2}$ACE Robotics\quad $^{3}$CUHK\\
$^{*}$Equal contribution\quad $^{\dagger}$Corresponding author}}

\makeatletter
\let\pace@oldmaketitle\@maketitle
\renewcommand{\@maketitle}{\pace@oldmaketitle
  \begin{center}
  \vspace{-0.4em}
  \includegraphics[width=\textwidth]{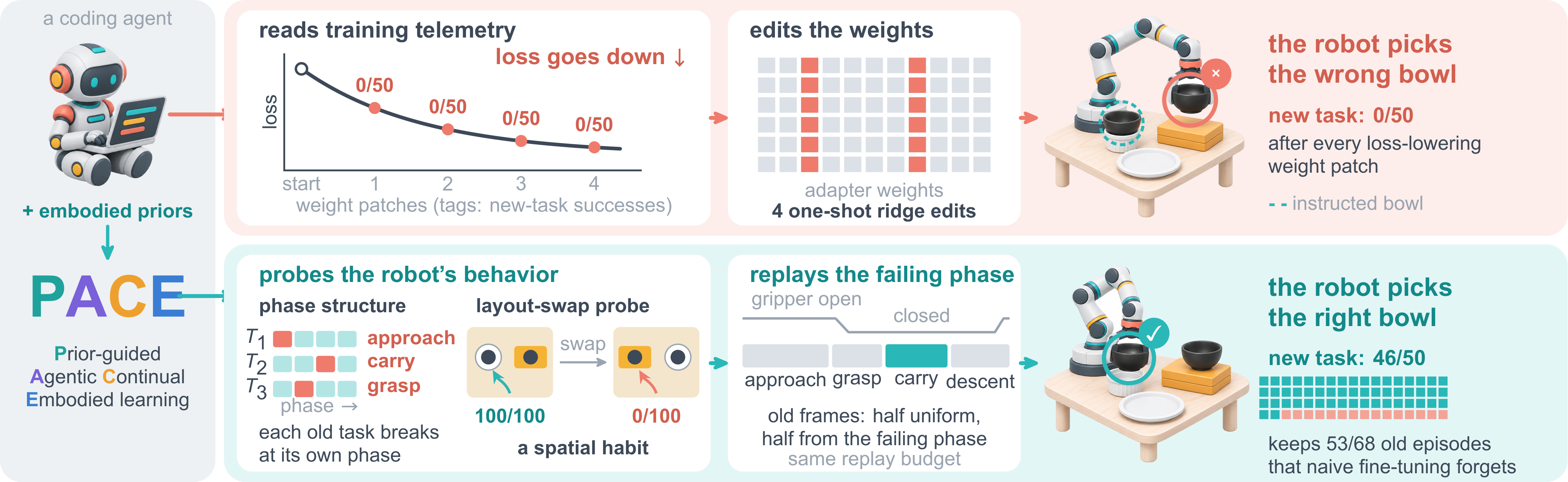}
  \end{center}
  \vspace{-0.5em}
  {\footnotesize \textsc{Fig.~1.}\hspace{0.5em}\teasercaption\par}
  \vspace{0.8em}}
\makeatother
\setcounter{figure}{1}

\maketitle

\begin{abstract}
Vision-language-action (VLA) policies must keep learning after deployment, yet continual fine-tuning erases skills in ways that training signals do not reveal: the loss falls while the robot reaches for the wrong object.
Coding agents that rewrite training loops promise to automate continual learning, but \emph{what should such an agent look at to decide what a robot must not forget?}
We formalize agentic embodied continual learning as a sequential decision problem and argue that its success hinges on the agent's \emph{observation interface}.
We present \method (Prior-guided Agentic Continual Embodied learning), which hands a coding agent three embodied priors as executable tools: the phase structure of manipulation, an ordered chain of counterfactual probes, and paired verification.
On a $\pi_{0.5}$ policy learning four LIBERO-Spatial tasks, an agent limited to training telemetry selects adapter channels no better than random ones, and its weight patches lower the loss without completing a single new-task episode.
\method's probes instead reveal that each old task is forgotten at its own phase and that apparent instruction following can be a spatial habit.
A replay rule derived from this diagnosis learns the new task while keeping 53 of 68 old-task episodes that naive fine-tuning forgets.
\end{abstract}

\IEEEpeerreviewmaketitle

\section{Introduction}
\label{sec:intro}

A robot deployed outside the lab will be asked to learn new tasks on the job, and every new task threatens the ones it already knows.
For vision-language-action (VLA) policies~\cite{brohan2023rt2,kim2024openvla,black2024pi0,intelligence2025pi05}, this continual learning problem is usually addressed with a fixed recipe, such as replay, regularization, or gradient projection, and judged by an average success rate.
Meanwhile, coding agents now run machine-learning experiments and steer training runs on their own~\cite{huang2024mlagentbench,lu2024aiscientist,bai2026reactive}, typically by reading training telemetry and rewriting code.

We handed embodied continual learning to such an agent, and it failed in a revealing way (Fig.~1, top).
On a $\pi_{0.5}$ policy~\cite{intelligence2025pi05} learning four LIBERO-Spatial tasks~\cite{liu2023libero}, an agent restricted to parameter-space levers either learns the new task and forgets the old ones, or keeps the old ones and never learns the new one.
Its channel choices retain no more old behavior than random ones, and its weight patches lower the calibration loss without completing a single new-task episode.
One patched policy lifts the bowl on the cookie box and carries it to the plate, leaving the instructed bowl untouched (Fig.~\ref{fig:case}).
The agent looks at the wrong evidence: on a robot, what must be preserved is a \emph{behavior} (approach the right object, grasp, lift, carry, place), and a loss averages over all of it.

We argue that the missing ingredient is \textbf{embodied prior knowledge}, and that it can be handed to an agent as code (Fig.~1, bottom).
\method keeps the coding agent in the loop but changes what it observes (Fig.~\ref{fig:overview}), through three priors drawn from how roboticists debug a policy.
Manipulation unfolds in \emph{phases} with distinct physical success conditions, so a lost skill can be traced to the phase where behavior first breaks.
A failure explanation must survive an ordered chain of \emph{counterfactual probes}, each changing one factor of the episode.
Closed-loop evaluation is noisy, so every claim is \emph{verified in pairs} on the same initial states.
With these tools, forgetting becomes something the agent can localize, explain, and repair.
This paper makes three contributions:
\begin{itemize}
\setlength{\itemsep}{1pt}\setlength{\parskip}{0pt}
\item \textbf{Problem formulation.} We formalize \emph{agentic embodied continual learning}, with the agent's observation interface as an explicit, testable variable and retention measured per initial state (Sec.~\ref{sec:problem}).
\item \textbf{Method.} \method packages three embodied priors as agent tools in a Diagnose--Update--Verify loop; phase-indexed replay turns a diagnosis into an update (Sec.~\ref{sec:method}).
\item \textbf{Evidence.} Across more than 30 trained or edited $\pi_{0.5}$ policies and episode-level case studies, we show that telemetry-only levers fail, that forgetting is phase-specific, and that target selection can be a spatial habit; a diagnosis-guided update learns the new task (46/50) while keeping 53 of 68 old episodes that naive fine-tuning forgets (Sec.~\ref{sec:evidence}).\end{itemize}

\section{Related Work}
\label{sec:related}

\subsection{Continual Learning for Robot Policies}
Classic remedies regularize important weights~\cite{kirkpatrick2017ewc}, replay experience~\cite{rolnick2019experience}, or project updates away from past-task subspaces~\cite{saha2021gpm,qiao2025pegp}; LIBERO~\cite{liu2023libero} made lifelong robot learning measurable, and skill libraries reduce forgetting on it~\cite{wan2024lotus}.
Recent VLA studies find that pretrained policies resist forgetting~\cite{liu2026resistant}, that sequential reinforcement-learning fine-tuning is a strong baseline~\cite{hu2026simple}, and that continual objectives help~\cite{zeng2026crlvla}.
After deployment, policies are also post-trained from human takeovers~\cite{li2026failpointx} or from their own mixed-quality rollouts~\cite{ren2026mixed}, and verdicts on continual updates of driving planners can reverse when the evaluation loop or the reference checkpoint changes~\cite{li2026continualdrive}.
These works fix the update rule in advance; we ask who decides what to protect, and on what evidence.

\subsection{Coding Agents in the Learning Loop}
Language models write robot programs~\cite{liang2023code}, rewards~\cite{ma2024eureka}, and skill libraries~\cite{wang2023voyager}, conduct ML experiments~\cite{huang2024mlagentbench,lu2024aiscientist}, and adjust update rules inside a single training run~\cite{bai2026reactive}.
Coding agents now also act as robot-learning engineers~\cite{ma2026rlebench} and turn a VLA's failed rollouts into corrective demonstrations~\cite{teng2026agentic}.
In driving, agentic models learn when to reconsider their decisions and refine skills from closed-loop failures~\cite{huang2026agentmot}, and orchestration systems revise their skills from execution records while model weights stay fixed~\cite{huang2026rosedrive}.
These agents improve the current task from losses, scores, or failures; \method asks what an update destroys on earlier tasks.
Phase awareness also schedules action chunks at test time~\cite{nie2026pace}; we use phases as a diagnostic and training prior.

\subsection{Diagnosing Robot Policies}
Imitation learners can latch onto nuisance correlates of the expert's action~\cite{dehaan2019causal}, LIBERO-trained VLAs collapse when layouts or instructions change~\cite{zhou2025liberopro}, and language models explain robot failures from summarized experience~\cite{liu2023reflect}.
Activation patching tests whether a VLA's actions depend on its instruction~\cite{wulff2026grounding}, and sequential tests compare two policies from few trials~\cite{snyder2025policy}.
\method turns such post-hoc analyses into tools that a coding agent calls while it learns.

\section{Problem Formulation}
\label{sec:problem}

\begin{figure*}[t]
  \centering
  \includegraphics[width=\textwidth]{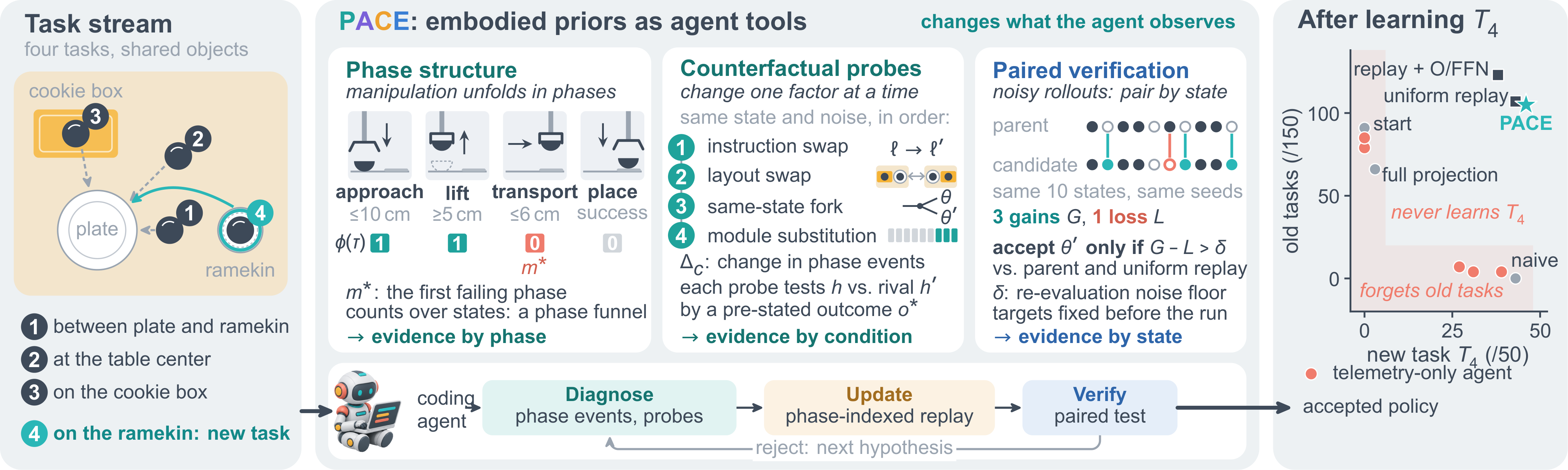}
  \caption{\textbf{\method overview.} Left: the four-task stream. Middle: three embodied priors as agent tools, with evidence indexed by phase, condition, and state, in a Diagnose--Update--Verify loop. Right: telemetry-only updates forget old tasks or never learn \Tnew; \method learns \Tnew and keeps most old successes.}
  \label{fig:overview}
\end{figure*}

\subsection{Continual Task Stream}
A VLA policy $\pi_\theta(a_{t:t+H}\mid o_t,\ell)$ maps an observation $o_t$ (images and proprioception) and an instruction $\ell$ to an action chunk.
It learns tasks $\mathcal{T}_1,\dots,\mathcal{T}_K$ in sequence; task $\mathcal{T}_k=(\ell_k,\mathcal{S}_k,\mathcal{D}_k)$ has an instruction, a fixed set $\mathcal{S}_k$ of evaluation initial states, and demonstrations $\mathcal{D}_k$, and the learner may keep a small memory $\mathcal{M}_{<k}$ of past frames.
A rollout $\tau(\theta,s,\ell)$ from initial state $s$ yields a binary success $y(\tau)$; simulator and sampling seeds are fixed per state.
We use $\pi_{0.5}$~\cite{intelligence2025pi05}: a frozen vision-language backbone conditions an 18-layer flow-matching~\cite{lipman2023flow} action expert (10 denoising steps, re-planning every 5 steps), and $\theta$ denotes rank-64 adapters~\cite{hu2022lora} on the expert's Q, O, and FFN projections.
Our stream has $K{=}4$ LIBERO-Spatial tasks (indices 1, 3, 4, 6, counted from 1; Fig.~\ref{fig:overview}, left).
They share one object set and differ in layout and in which black bowl is the target, so each new target conflicts with the old ones: naive fine-tuning forgets every old episode (Table~\ref{tab:main}), unlike the milder forgetting reported for pretrained VLAs~\cite{liu2026resistant}.
The start policy learned \Tone--\Tthree in sequence with gradient projection (below); $|\mathcal{S}_k|=50$, $|\mathcal{D}_4|=39$, and $\mathcal{M}$ holds 200 frames per past task.

\subsection{Behavioral Acquisition and Retention}
Let $\theta^{-}$ be the policy before learning $\mathcal{T}_k$, and let $\mathcal{P}_k=\{(j,s): j<k,\ s\in\mathcal{S}_j,\ y(\tau(\theta^-,s,\ell_j))=1\}$ be the old episodes it solves.
We score a candidate $\theta$ by
\begin{align}
\Acq(\theta)&=\textstyle\sum_{s\in\mathcal{S}_k} y\bigl(\tau(\theta,s,\ell_k)\bigr),\nonumber\\
\Ret(\theta)&=\textstyle\sum_{(j,s)\in\mathcal{P}_k} y\bigl(\tau(\theta,s,\ell_j)\bigr).
\label{eq:acqret}
\end{align}
Because seeds are fixed per state, comparing $\theta$ with a reference $\theta'$ yields gains $G(\theta,\theta')$ and losses $L(\theta,\theta')$ on the same episodes, not a difference of totals.
Retention is thus defined over \emph{behaviors that already worked}, not an aggregate rate.

\subsection{Agentic Continual Learning}
A coding agent $\mathcal{A}$ produces $\theta_k$ through rounds $n=1,\dots,N$, starting from $\theta_0=\theta^-$.
In round $n$ it reads its evidence $\E_{n-1}$ and emits a program $a_n\in\mathcal{U}=\mathcal{U}_d\cup\mathcal{U}_u\cup\mathcal{U}_v$: a \emph{diagnostic} program that runs the current policy under a controlled intervention, an \emph{update} program that trains or edits it (protection strengths, replay sampling, auxiliary losses, weight patches), or a \emph{verification} program that accepts or rejects a candidate.
With $\theta_n$ the policy after round $n$, the environment answers through an \emph{observation map} $O$, so that $\E_n=\E_{n-1}\cup O(a_n,\theta_n)$.
The pair $\I=(O,\mathcal{U})$ is the agent's \emph{interface}, and the problem is
\begin{equation}
\max_{\mathcal{A}}\ \mathbb{E}\bigl[\Acq(\theta_N)+\lambda\,\Ret(\theta_N)\bigr]\quad\text{s.t.}\quad \textstyle\sum_n c(a_n)\le B,
\label{eq:obj}
\end{equation}
where $\theta_k=\theta_N$, $\lambda\ge 0$ weighs retention, and $c(a_n)$ charges compute and agent calls against a budget $B$.
Agents that tune a training run from its statistics~\cite{huang2024mlagentbench,bai2026reactive} use a \emph{telemetry interface} $\I_{\mathrm{tel}}$: $O$ returns losses, gradient and projection statistics, and success counts on a few development states, and $\mathcal{U}$ acts on parameters.
Its main lever here is PEGP~\cite{qiao2025pegp}, gradient projection~\cite{saha2021gpm} for adapters, with a per-group strength $\kappa_g\in[0,1]$ from full projection ($0$) to plain fine-tuning ($1$), $g\in\{\mathrm{Q},\mathrm{O},\mathrm{FFN}\}$.
\method keeps $\mathcal{U}$ and $B$ but replaces $O$ by an \emph{embodied interface} $\I_{\mathrm{emb}}$, whose outputs are indexed by phase, counterfactual condition, and initial state (Sec.~\ref{sec:method}).
Our central question is whether changing $O$ alone, with $\mathcal{U}$ and $B$ fixed, raises the attainable value of Eq.~\eqref{eq:obj}.

\section{\method: Embodied Priors as Agent Tools}
\label{sec:method}

\method instantiates the embodied interface $\I_{\mathrm{emb}}$ with three tool libraries that encode what roboticists do implicitly when they debug a policy, and with a Diagnose--Update--Verify procedure (Alg.~\ref{alg:pace}) that fixes how the agent may use them.
The tools need no task-specific code, only object poses and the gripper command, with thresholds set once per suite.

\subsection{Phase Structure}
A rollout $\tau$ is mapped to a monotone vector of phase events $\phi(\tau)\in\{0,1\}^4$: \emph{approach} (within 80 steps, the gripper comes within 10\,cm of the target before it first closes), \emph{lift} (the target rises $\ge$5\,cm for three consecutive samples), \emph{transport} (the target comes within 6\,cm of the goal), and \emph{place} (LIBERO's success check).
Counting each event over its own denominator summarizes a policy as a funnel; the first failing phase $m^\star(\tau)$ localizes the lost skill.
The same prior uses the commanded gripper signal to cut demonstrations into windows $W^{m}$, \emph{approach} (before the first closure), \emph{grasp} (around it), \emph{carry} (closed until release), and \emph{descent} (its final lowering), so that an update can address one phase.
Our phase-indexed replay draws old-task frames $x$ from
\begin{equation}
q_j(x)=(1-\rho)\,\mathrm{Unif}(\mathcal{M}_j)+\rho\,\mathrm{Unif}(\mathcal{M}_j\cap W^{m_j}),
\label{eq:phasereplay}
\end{equation}
where $m_j$ is the failing phase that diagnosis reports for old task $j$ and $\rho=\tfrac12$; the rule itself is task-agnostic, and the task mix and replay budget stay unchanged.

\subsection{Counterfactual Probes}
A probe $c$ re-runs rollouts from its states $\mathcal{S}_c$ with exactly one factor changed and reports the paired effect $\Delta_c=\frac{1}{|\mathcal{S}_c|}\sum_{s\in\mathcal{S}_c}\bigl[\phi(\tau_c(s))-\phi(\tau(s))\bigr]$.
Once the failing phase is localized against a reference policy, the chain runs four probes in order: (1)~\emph{instruction swap}: same scene and noise, an instruction naming the other target; (2)~\emph{layout swap}: same instruction, the two bowl--support pairs exchanged, separating relation following from a location habit; (3)~\emph{same-state fork}: an identical simulator state continued with other weights, plus a re-plan-only control; and (4)~\emph{module substitution}: attention outputs of chosen action-expert layers swapped between two conditions to localize a control point.
Before each probe, the agent states a hypothesis $h$, a rival $h'$, and a separating observation $o^\star$.

\subsection{Paired Verification}
Re-evaluating one checkpoint flips 24 of 150 old-task outcomes even with identical seeds; paired verification therefore estimates a noise floor $\delta$ from repeated evaluations of identical weights and fixes the target subsets before a candidate is run.
A candidate $\theta'$ is accepted only if
$G(\theta',\theta)-L(\theta',\theta)>\delta$ and $G(\theta',\theta_{\mathrm{base}})-L(\theta',\theta_{\mathrm{base}})>\delta$ on the pre-registered subset,
that is, it must beat both its parent and a budget-matched baseline such as uniform replay, with gains and losses counted at the targeted phase event.

\begin{algorithm}[t]
\caption{\method for task $\mathcal{T}_k$}
\label{alg:pace}
\begin{algorithmic}[1]
\REQUIRE $\theta$, $\mathcal{T}_k$, memory $\mathcal{M}_{<k}$, baseline $\theta_{\mathrm{base}}$, budget $B$
\STATE $\delta\leftarrow$ verify.noise\_floor$(\theta)$; \ $\E\leftarrow$ phases.funnel$(\theta,\mathcal{T}_{\le k})$
\WHILE{budget $B$ not exhausted}
  \STATE $(h,h',o^\star)\leftarrow\mathcal{A}(\E)$ \hfill\COMMENT{hypothesis, rival, test}
  \IF{$h$ and $h'$ are not separated by $\E$}
    \STATE $\E\leftarrow\E\cup$ probes.next$(o^\star)$ \hfill\COMMENT{Diagnose}
  \ELSE
    \STATE $\theta'\leftarrow$ train$(\mathcal{A}.\mathrm{recipe}(h,\E))$, e.g. Eq.~\eqref{eq:phasereplay} \hfill\COMMENT{Update}
    \STATE $\E\leftarrow\E\cup$ verify.report$(\theta')$ \hfill\COMMENT{gains, losses}
    \IF{verify.accept$(\theta',\theta,\theta_{\mathrm{base}},\delta)$}
      \STATE $\theta\leftarrow\theta'$ \hfill\COMMENT{Verify}
    \ENDIF
  \ENDIF
\ENDWHILE
\RETURN $\theta$
\end{algorithmic}
\end{algorithm}

\subsection{Agent Interface}
Tools are documented functions that return compact evidence cards (counts with denominators, per-state tables, funnels).
A Claude Opus~5.5 agent writes diagnostic queries and update proposals, a Codex agent implements updates, and a fixed harness checks every call against the allowed menu and logs each request, prediction, and decision. Held-out states and layouts never reach the agent.
The telemetry-only baseline uses the same agents, harness, and budget with $\I_{\mathrm{tel}}$.

\section{Findings}
\label{sec:evidence}

\begin{figure*}[t]
  \centering
  \includegraphics[width=\textwidth]{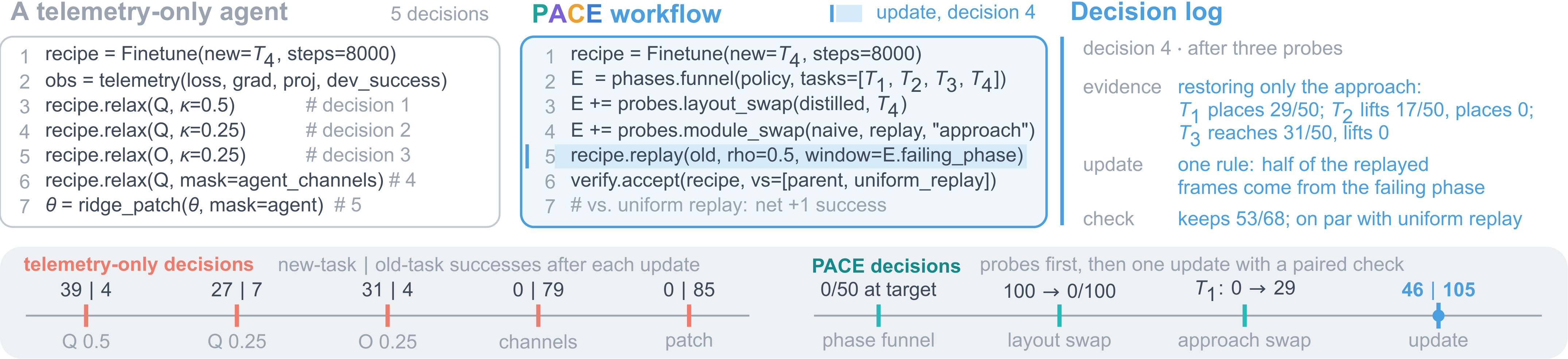}
  \caption{\textbf{\method in action.} Programs of the telemetry-only agent and of the \method workflow behind phase-indexed replay (top); decision timelines (bottom).}
  \label{fig:demo}
\end{figure*}

\begin{table}[t]
\centering
\caption{Successes (/50) after learning \Tnew; Old sums \Tone--\Tthree (/150); $\Ret$ of Eq.~\eqref{eq:acqret} counts the start policy's 91 old successes kept.}
\label{tab:main}
\setlength{\tabcolsep}{2.5pt}
\renewcommand{\arraystretch}{1.0}
\footnotesize
\begin{tabularx}{\columnwidth}{X*{6}{N}p{9.4mm}}
\toprule
Learner / update & \Tone & \Ttwo & \Tthree & \Tnew & Old & $\Ret$ & \\
\midrule
Start (before \Tnew) & 18 & 28 & 45 & 0 & 91 & 91 & \databar{91}{cSlate!45} \\
\quad re-evaluated & 17 & 25 & 41 & -- & 83 & 75 & \databar{75}{cSlate!45} \\
Naive fine-tuning & 0 & 0 & 0 & 43 & 0 & 0 & \\
Full projection ($\kappa{=}0$) & 25 & 21 & 20 & 3 & 66 & 48 & \databar{48}{cSlate!45} \\
\grouprow{8}{Telemetry-only agent, no replay}
Relax Q, $\kappa{=}0.5$ & 4 & 0 & 0 & 39 & 4 & 0 & \\
Relax Q, $\kappa{=}0.25$ & 7 & 0 & 0 & 27 & 7 & 0 & \\
Relax O, $\kappa{=}0.25$ & 4 & 0 & 0 & 31 & 4 & 1 & \\
Agent-chosen channels$^{a}$ & 22 & 27 & 30 & 0 & 79 & 62 & \databar{62}{cCoral} \\
Random channels$^{a}$ & 26 & 23 & 30 & 0 & 79 & 63 & \databar{63}{cCoral} \\
Agent weight patch$^{b}$ & 19 & 26 & 40 & 0 & 85 & 77 & \databar{77}{cCoral} \\
\grouprow{8}{Replay baselines}
Uniform replay & 48 & 28 & 31 & 43 & 107 & 68 & \databar{68}{cSlate} \\
Replay + O/FFN protection$^{c}$ & 44 & 38 & 41 & 38 & 123 & 79 & \databar{79}{cSlate} \\
\grouprow{8}{\method (diagnosis-guided update)}
\rowcolor{cTealL}Phase-indexed replay & 49 & 26 & 30 & 46 & 105 & 63 & \databar{63}{cTeal} \\
Approach distillation$^{d}$ & 22 & 17 & 37 & 30 & 76 & 59 & \databar{59}{cTeal} \\
\bottomrule
\end{tabularx}\\[2pt]
\parbox{\columnwidth}{\scriptsize Re-evaluating identical weights flips 24/150 old outcomes. 8{,}000 steps; $^{a}$2{,}000. $^{b}$One of four patches; ridge edit, same mask as a rule-based edit. $^{c}$Chosen by the telemetry-only agent once replay was allowed. $^{d}$Start policy's approach distilled under old instructions; base: Q at $\kappa{=}0.5$, partial replay.}
\end{table}

\begin{figure*}[t]
  \centering
  \includegraphics[width=\textwidth]{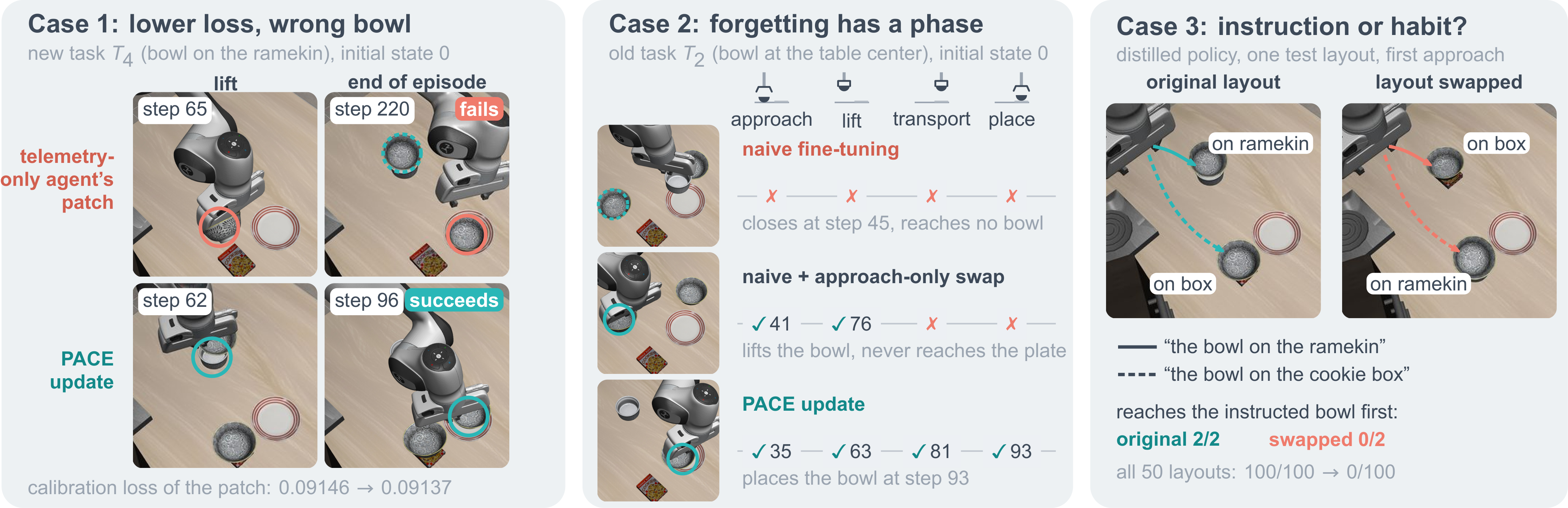}
  \caption{\textbf{Case study.} Case~1: with a loss-lowering patch, the policy carries the wrong bowl to the plate; the \method update succeeds. Case~2: phase-event steps on one old-task state. Case~3: after a layout swap, the distilled policy reaches the same locations.}
  \label{fig:case}
\end{figure*}

The findings follow the agent's loop: what telemetry misses (Sec.~\ref{sec:telemetry}), what the priors reveal (Secs.~\ref{sec:phase} and~\ref{sec:habit}), how a diagnosis becomes an update (Sec.~\ref{sec:replay}), and how the priors shape the agent's inquiry (Sec.~\ref{sec:inquiry}).

\subsection{Telemetry Hides What Is Lost}
\label{sec:telemetry}
Telemetry did not show the agent (Fig.~\ref{fig:demo}, left) which channels carried the old tasks: the adapter channels it chose kept as many old episodes as random ones (79/150 each; $\Ret$ 62 vs.\ 63), and restoring the 16 channels it named as carrying the trade-off left \Tthree at 1/50, as did restoring 16 random ones.
Its levers also failed: reading losses and success counts on five of the 50 states per task, it tuned protection over three rounds, and every setting that learned \Tnew (27--39/50) kept at most 7 of 150 old episodes.
Four weight patches \emph{all lowered the calibration loss} (the flow-matching loss on the \Tnew demonstrations they were fit to) by 0.1--1.7\% \emph{and all scored 0/50 on \Tnew}.
When replay was allowed, the agent chose replay with O/FFN protection, which scores highest overall (161/200); a layout-swap probe shows that its \Tnew successes rest on a spatial habit (Sec.~\ref{sec:habit}).

\subsection{Forgetting Is Phase-Specific}
\label{sec:phase}
Module substitution shows that each old task is lost at a \emph{different} phase.
When the naive policy (0/50 on every old task) receives uniform replay's attention outputs in action-expert layers 12--17 during the approach only, \Tone recovers 29/50 placements, \Ttwo lifts the bowl in 17/50 but places none, and \Tthree reaches the bowl in 31/50 but lifts none.
What must be protected is thus the approach of one task, the carry of another, and the grasp of a third.

\subsection{Instruction Following Can Be a Spatial Habit}
\label{sec:habit}
On \Tnew, the start policy reached the target bowl first in 0 of 50 episodes and the other bowl first in 37.
Yet a linear readout of the keys and values its action expert receives recovers the target side in 200/200 and 199/200 trials over 50 new layouts: the information is present, but the behavior ignores it.
A policy trained on \Tnew with cross-instruction action distillation reaches the instructed bowl first in 100/100 trials, but in 0/100 after a layout swap, returning to the familiar side; replay with O/FFN protection behaves alike (9/10 $\to$ 0/10) while placing 38/50 on \Tnew.
Replacing the attention outputs of action-expert layers 12--17 with those computed under the other instruction redirects the first approach in 196/200 closed-loop trials; outputs from the swapped image under the same instruction never do (0/200).

\subsection{Diagnosis-Guided Replay Recovers Lost Behavior}
\label{sec:replay}
From the localizations of Sec.~\ref{sec:phase}, we derive the phase-indexed replay of Eq.~\eqref{eq:phasereplay} at the replay budget of uniform replay.
On 68 old episodes fixed beforehand (solved by the start policy and by uniform replay, forgotten by naive fine-tuning), it keeps 53 while placing 46/50 on \Tnew, the highest new-task score in Table~\ref{tab:main}.
It matches uniform replay in total successes (151 vs.\ 150/200).
The phase funnel traces 10 of its 15 remaining failures to the final descent, where the bowl reaches the plate but is never set down on it.
A follow-up with added descent samples fixes 4 failures but breaks 5 kept episodes and, across all 200 episodes, gains and loses 15 each: a trade-off that paired verification exposes and totals conceal.

\subsection{Priors Structure the Agent's Inquiry}
\label{sec:inquiry}
Inside the harness, the same Opus agent diagnosed target selection on a frozen policy twice, with and without the probe chain, under the same tools and budget.
With the chain, it tested the instruction swap before the layout swap and predicted the swap's outcome for both instructions; without it, it went straight to the layout swap and predicted one of two.
Both sessions reached the correct diagnosis on held-out layouts, and the chain sharpened the agent's predictions.

\subsection{Case Study: Three Episodes up Close}
\label{sec:case}
Fig.~\ref{fig:case} shows episodes re-run from archived seeds that reproduce their recorded outcomes.
In Case~1 (\Tnew, state~0), the agent that placed the patch had itself warned that, without old-task samples or closed-loop evaluation, retention ``cannot be judged'' (translated).
Despite the lower calibration loss (0.09146 $\to$ 0.09137), the patched policy lifts the bowl on the cookie box at step~65 and carries it to the plate, just as the unpatched start policy does; from the same state, the \method update lifts the instructed bowl at step~62 and places it at step~96.
Case~2 (\Ttwo, state~0) shows phase-specific forgetting within one episode: naive fine-tuning closes the gripper at step~45 without reaching a bowl, the approach-only substitution lifts the bowl at step~76 but never carries it to the plate, and the \method update places it at step~93.
Case~3 replays the spatial habit of Sec.~\ref{sec:habit} on one layout: under either instruction, the distilled policy first reaches the instructed bowl, but once the two bowls trade places with their supports, it first reaches the other one, and so does replay with O/FFN protection.

\section{Conclusion}
\label{sec:conclusion}

A coding agent that reads only training telemetry cannot see which behaviors an update destroys (Sec.~\ref{sec:telemetry}); one that calls embodied priors as tools can.
\method's probes localize forgetting to phases and expose the spatial habit behind apparent instruction following (Secs.~\ref{sec:phase} and~\ref{sec:habit}), and a replay rule derived from this diagnosis learns the new task while recovering most of the forgotten behavior (Sec.~\ref{sec:replay}).
The priors also suit a real robot: phase events can read the gripper command and a tracked object pose, an instruction or layout swap changes only the prompt or the scene, and paired verification needs only repeated trials from matched initial states.
Extending this evidence to physical robots, longer task streams, and other agents is the next step toward a standard interface through which coding agents keep a deployed policy learning without erasing old skills.

\bibliographystyle{plainnat}
\bibliography{refs}
\end{document}